\documentclass[
]{ceurart}

\usepackage{listings} 
\usepackage{url}
\usepackage{todonotes}
\usepackage{dirtytalk} 
\usepackage{appendix}
\begin{document}

\copyrightyear{2026}
\copyrightclause{Copyright for this paper by its authors. Use permitted under Creative Commons License Attribution 4.0 International (CC BY 4.0).}

\conference{Second International TEXT2SPARQL Challenge, Co-Located with Text2KG at ESWC26, May 10, 2026, Dubrovnik, Croatia.}

\title{Refining ARUQULA vs. Rebuilding It from Scratch at Text2SPARQL 2026: When Less Is Not (Yet) More}


\author[A]{Felix Brei}[%
orcid=0009-0008-5245-6655,
email=brei@infai.org,
]\cormark[1]

\author[A,B]{Lars-Peter Meyer}[%
orcid=0000-0001-5260-5181,
email=LPMeyer@infai.org,
]\cormark[1]

\author[A,C]{Johannes Frey}[%
orcid=0000-0003-3127-0815,
email=frey@informatik.uni-leipzig.de,
]

\address[A]{Institute for Applied Informatics at Leipzig University, Goerdelerring 9, 04109 Leipzig, Germany}
\address[B]{Chemnitz Technical University, Germany}
\address[C]{Leipzig University, Germany}

\cortext[1]{Corresponding author.}

\begin{abstract}
  RDF Knowledge Graphs get more and more important, but querying them with SPARQL can get quite difficult.
  Thus the second Text2Sparql challenge evaluates systems to translate natural language questions into valid SPARQL queries for a given RDF Knowledge Graph.
  We submitted and discuss here two LLM agents with some tools for this challenge: an updated ARUQULA and a clean rewrite based on LangGraph and tool calls.
  The goal of this paper is not to provide a deep architectural analysis, but an honest engineering post-mortem.
\end{abstract}


\maketitle

\begin{picture}(0,0)
  \put(\dimexpr\paperwidth-1.6in\relax, -1.1in){%
    \makebox(0,0)[r]{\rotatebox{90}{\LARGE peer reviewed and \href{https://doi.org/10.15488/22504}{published in proceedings} of \href{https://text2sparql.aksw.org/2026/}{Text2Sparql Challenge 2026}}}%
  }
\end{picture}

\section{Introduction}


Knowledge graphs have become a staple in many areas, be it publicly funded research projects, data lakes in large corporations, or anywhere else.
When using such technologies, we are often not just interested in retrieving raw answers to our inquiries, but in obtaining a validated query that we can execute over and over again whenever we need updated results.

Creating these queries can often be a major hurdle when integrating knowledge graphs into tech stacks and business logic.
To spur work in this, the Agile Knowledge Engineering and Semantic Web (AKSW) e.V. has organized a challenge where participants had to turn natural language questions that a user or business might have into a valid SPARQL query that returns the correct results.

In this paper, we will introduce our two contenders for the crown. 
The first is an updated redeployment of our ARUQULA approach~\cite{ref:Brei2025} from the previous year's 1st Text2Sparql Challenge~\cite{text2sparql2025}.
The second one is an attempt at recreating this agent from scratch, leaving out any potential overhead and focusing only on the core aspects.

The remainder of this paper is structured as follows: After giving an overview of related work in the field, we provide a description of the architectures of the agents.
Finally, we evaluate the challenge results and try to answer the question of whether the leaner rewrite approach beats the original agent, or falls behind.

\subsection{Contributions}

Our work provides insights into how an LLM agent approaches both known and unknown knowledge graphs.
The detailed analysis of the tool call history should aid other researchers and agent designers in deciding which tools to supply to their agents.

\section{Related Work}

Text2Sparql is a special part of the active Knowledge Graph Question Answering (KGQA) field~\cite{Hoeffner2017SurveychallengesQuestion,Fu2020SurveyComplexQuestion}.
For KGQA exist several benchmark datasets, important recent ones are LC-QuAD~\cite{Dubey2019LCQuAD2.0}, QALD~\cite{Usbeck2023QALD10}, Bestiary~\cite{Kovriguina2023SPARQLGENOP}, SciQA~\cite{Auer2023SciQAScientificQuestion}and SPINACH~\cite{Liu2024Spinach}.
There exist even automatic benchmark dataset generators like Queryfy dataset generator~\cite{Brei2024Queryfy}, a common benchmark infrastructure~\cite{Usbeck2019Benchmarkingquestionanswering} and a leaderboard~\cite{Perevalov2022KgqaLeaderboard}.

While early work used e.g. machine learning for the Text2Sparql task (e.g. \cite{Soru2017SparqlForeignLanguage}, later experiments evaluated the potential of LLMs~\cite{Meyer2023ExperimentsWithChatGPT} with several drawbacks.
After these initial experiments, some work tested the impact of the context~\cite{Kovriguina2023SPARQLGENOP,Meyer2024AssessingSparqlCapabilititesLLM} or the capabilities of small language models~\cite{Brei2024LeveragingSmallLanguage}, later work based on the LLM-KG-Bench framework~\cite{Meyer2023DevelopingScalableBenchmark,Meyer2025LLMKGBench3} showed a prevalence of larger models~\cite{Frey2024AssessingEvolutionLLM,Heim2025ScalingLawsKgeTasks,Meyer2025EvaluatingLLMsForRdf}.

Already 2024 SPINACH~\cite{Liu2024Spinach} was introduced with then impressive results.
But it was focused on question answering for Wikidata.
Thus we decided to take the good ideas and generalize it as ARUQULA\cite{ref:Brei2025} for the first Text2Sparql challenge~\cite{text2sparql2025} last year.
The results in this challenge encouraged us, and when looking at the participants of the first Text2Sparql challenge~\cite{text2sparql2025,ref:Berezin2025,ref:Dorsch2025,ref:Brei2025,ref:Perevalov2025,ref:Soru2025,ref:Wardenga2025}, agentic approaches~\cite{yao2023react,Sun2023ThinkGraphDeep} scored best.

\section{Submitted Systems Architecture}

\subsection{ARUQULA-2026}

Based on the analysis \cite{ref:Brei2025} of our TEXT2SPARQL challenge 2025 results for ARUQULA, we resubmitted ARUQULA \cite{ref:Brei2025} to this years challenge with slight changes to the configuration and setup. 

We optimized the prompt with more guidelines and rules e.g. \say{Confirm all your assumptions with appropriate tool calls}. 
We also added a line to enforce validation of the final SPARQL query, to make sure that the final answer of the agent does not produce errors.
Furthermore, since the original ARUQULA sometimes took a shortcut by returning answers derived from its world knowledge via a simple \verb|SELECT| statement, we added the line \say{Do not ... inject data from your world knowledge as a shortcut ...}.
For example if a user asked \say{Who is the mayor of Leipzig?}, the agent would simply return a query that selected \verb|dbr:Burkhard_Jung| directly, instead of a query that selected the person that has the relation \verb|dbp:mayor| with \verb|dbr:Leipzig|. 

Besides that, we increased the recursion limit for the Corporate KG from 15 to 25 due to last year's agent not being able to explore the graph structure and formulate a valid SPARQL query under these constraints. And finally, the prompt was extended to make sure that the agent formulates queries that match the language that is used by the knowledge graph, which might differ from the language that the question is in. This is necessary for example when the user asks a question in German, targeting the Corporate KG, which itself uses English for its concepts. 
We also reconfigured the handling (of tool calls for) Spanish questions w.r.t. the DBpedia dataset evaluation strategy of the challenge. The challenge evaluation is setup in a way that it does not make use of the Spanish subgraph but instead uses the English DBpedia versions as well. 

\subsection{Rewrite}

Since ARUQULA is based on SPINACH~\cite{Liu2024Spinach}, it carries with it all the extra code that was created during development, which might not even be used in the final product.
We ourselves tried several different approaches, which led to a certain amount of artifacts being left over in the code base.

After all those lessons learned and the success of ARUQULA~\cite{ref:Brei2025} in the previous challenge,  we wanted to use this opportunity to recreate this agent from scratch.
Our goal was to migrate the code from LangChain to LangGraph, in order to make it more maintainable and more abstract.
We also cleaned up the project structure to make it more obvious where a user should place additional tools, or modify the graph structure.

To achieve this, we started with a basic LangGraph setup following the structure that is recommended by the LangChain team \footnote{\url{https://docs.langchain.com/oss/python/langgraph/application-structure\#python-requirements-txt}}.
We dropped the \verb|prebuilt.create_react_agent| method that was used originally because it is now marked as deprecated \footnote{\url{https://reference.langchain.com/python/langgraph.prebuilt/chat_agent_executor/create_react_agent}} and built the graph from individual nodes instead.
This allowed us greater flexibility and made it easier to hook into the individual steps.
We then ported over all original tools that were used during the last challenge and made sure that each one worked before moving on to the next.
On top of that, we modified the logging to use LangFuse, since the original logging produces unstructured text, whereas LangFuse gives us JSON objects that make it easier to reference the whole message history, tool calls and metadata.

\section{Experimental Evaluation}

\subsection{Experimental Settings}

Besides the endpoints INFAI-ETI-AND-FRIENDS-A and -B that we will discuss in the section below, we submitted a third endpoint: INFAI-ETI-AND-FRIENDS-C.
Our original intent was to host a Claude-based agent at this endpoint, but internal testing showed that it was too slow and expensive.
During the challenge, we deployed a version of endpoint B there with some bug fixes and a different LLM backend (GPT-5.4 instead of GPT-4.1-Mini).
Because of this inconsistency during the evaluation phase, we omit this endpoint from further analysis.
Nonetheless this experimental endpoint scored an $f1$ value of $0.452$ on the Corporate KG.
Unfortunately, due to technical issues, endpoint C failed the DBpedia run completely and achieved a straight $0.0$.

\subsection{Results and Discussion}

\subsubsection{Updated ARUQULA - Endpoint INFAI-ETI-AND-FRIENDS-A}

\begin{figure}
    \centering
    \includegraphics[width=0.45\linewidth]{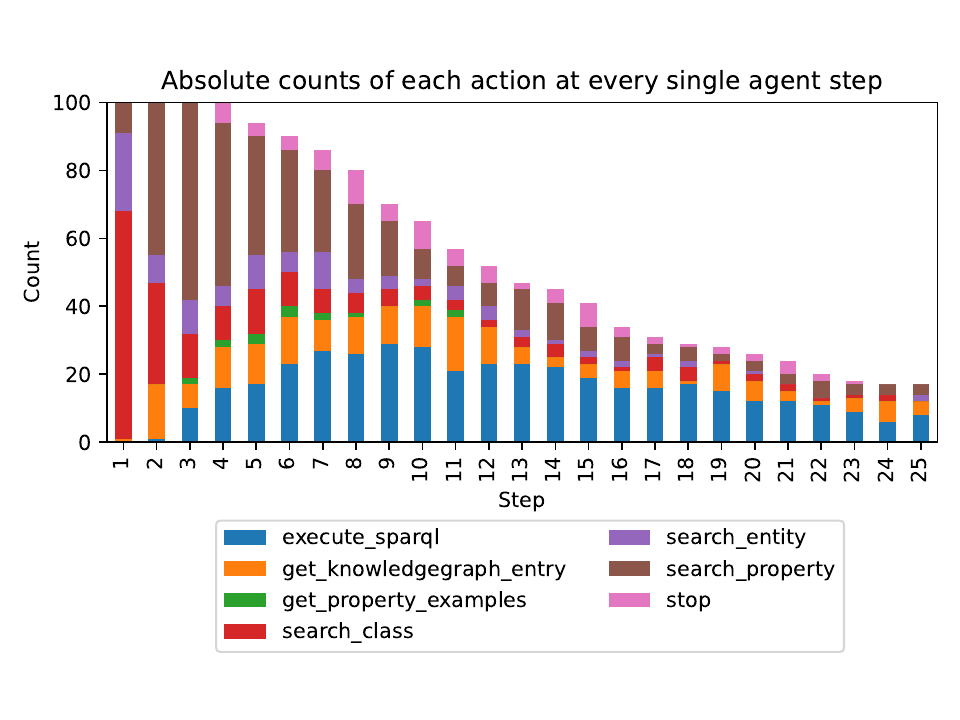}
    \includegraphics[width=0.45\linewidth]{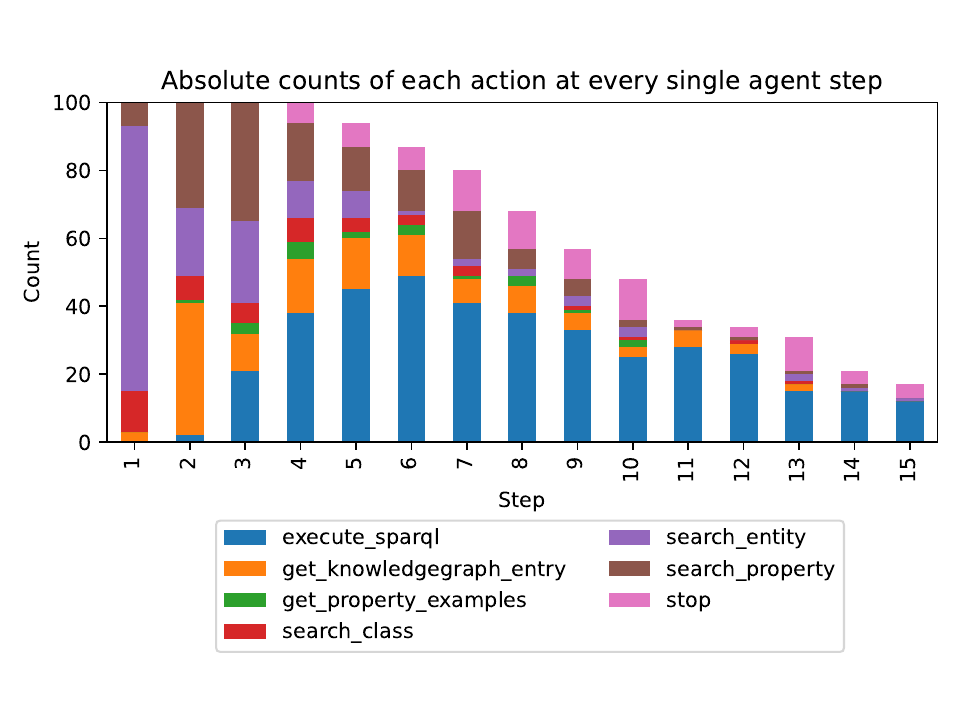}
    \caption{Absolute count of each action that was taken at each step during agent execution (left: Corporate, right: DBpedia).}
    \label{fig:absolute_counts}
\end{figure}

The official score that ARUQULA achieved according to the organizers is an $f1$ of $0.593$ with a recall of $0.623$ and a precision of $0.593$, placing it firmly in second place overall.
We can see from figure \ref{fig:absolute_counts} that there is a major difference between the DBpedia and Corporate knowledge graphs in how the agent tackled the challenge.
In the vast majority of cases for the Corporate KG the agent began with a \verb|search_class| call, which makes sense because the underlying LLM should have no prior knowledge of the structure and classes in use for this specific graph.
On the other hand, when dealing with DBpedia, the agent dove straight into \verb|search_entity|, relying on its world knowledge about the well-known DBpedia structure, to quickly find the entity that maps to the subject or object of a given question.
After this initial phase, both cases converged on a similar structure.
For example, there was a rise in \verb|execute_sparql| calls until step 10 for Corporate (6 for DBpedia), which was followed by a slow decline as progressively more questions were converted into SPARQL queries.
This is in line with the updated system prompt, which asked the agent explicitly to verify its final query by calling this tool again.
This slight lag on the Corporate KG is also visible in table \ref{tab:num_stop_per_step}.
Whereas in the case of DBpedia the agent managed to convert more than half of the questions by the end of step 9, for the Corporate KG the halfway point was only reached after step 12.

Also striking is the total number of tool calls as seen in table \ref{tab:commands}.
When dealing with the Corporate KG, the agent was allotted a recursion limit of $25$ instead of $15$ to allow for more tool calls due to the unknown structure of the graph.
However, despite this roughly $67\%$ increase, the number of calls to \verb|execute_sparql| was about the same, whereas \verb|search_property| was called more than $2.5$ times as often and \verb|search_class| more than four times as often.
On the other hand, \verb|search_entity| was executed about one-third less often, which lines up with our other observations and again hints at the LLM trying to understand the structure of the unknown Corporate KG before executing queries.
This initial exploration phase paid off: The overall $f1$ score that the agent achieved on the Corporate KG was $0.633$, whereas for DBpedia it reached $0.552$.

\subsubsection{Rewrite - Endpoint INFAI-ETI-AND-FRIENDS-B}

According to the official evaluation\footnote{\url{https://text2sparql.aksw.org/2026/results/}}, the agent rewrite achieved an $f1$ score of $0.196$, with a precision of $0.218$ and a recall of $0.235$, which put it in last place.

We identified several possible reasons for that.
The system prompt was kept deliberately short, focussing only on very specific rules that should guide the behaviour of the agent.
This idea turned out to be detrimental.
As we can see from the performance of the original ARUQULA, the agent profits heavily from more structure and guidance.

A second factor was a deployment error.
The agent can make use of a tool to search a vector database in order to map subject names to their DBpedia identifiers.
Unfortunately, while deploying the agent to our server, we accidentally set the environment variable to the wrong host, which led to the tool not working properly and instead returning an error.
Interestingly, the agent noticed this and worked around it by using the \verb|execute_sparql| tool instead.
This detour, however, led to aborted queries due to overall timeouts, or the agent hitting its maximum recursion depth.

Furthermore, because we did not limit the length of results that were returned by the tools, the content length quickly exploded.
This meant that we had to fall back on a GPT-4.1-Mini variant intended for large context windows, which led to yet another increase in processing time, resulting in even more timeout exceptions.

\begin{figure}
    \centering
    \includegraphics[width=0.45\linewidth]{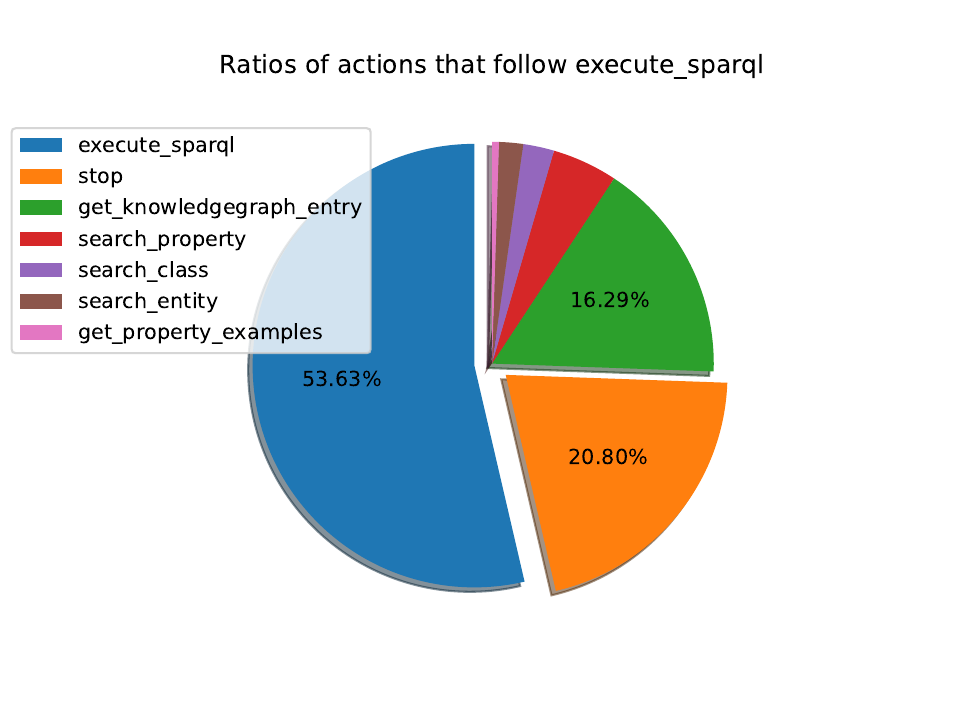}
    \includegraphics[width=0.45\linewidth]{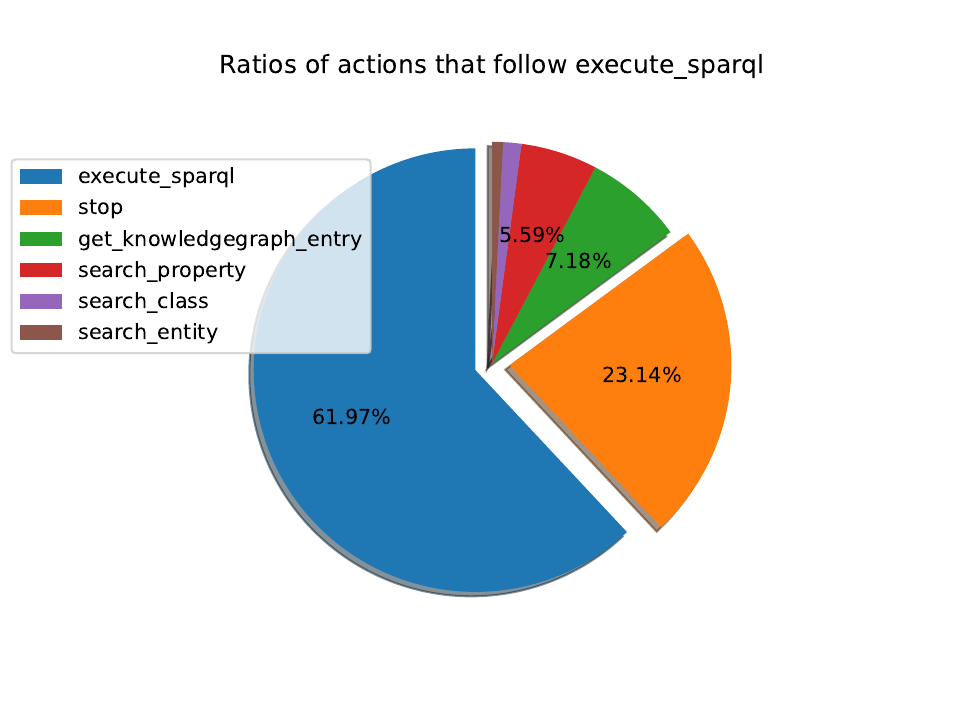}
    \caption{Ratios of actions taken directly after an \lstinline{execute_sparql} step. On the left are the ratios for the Corporate KG, on the right for DBpedia. For example, in the case of DBpedia, in ca. $23\%$ of cases this action was followed by a tool call to \lstinline{stop}.}
    \label{fig:after_execute}
\end{figure}

\begin{figure}
    \centering
    \includegraphics[width=0.45\linewidth]{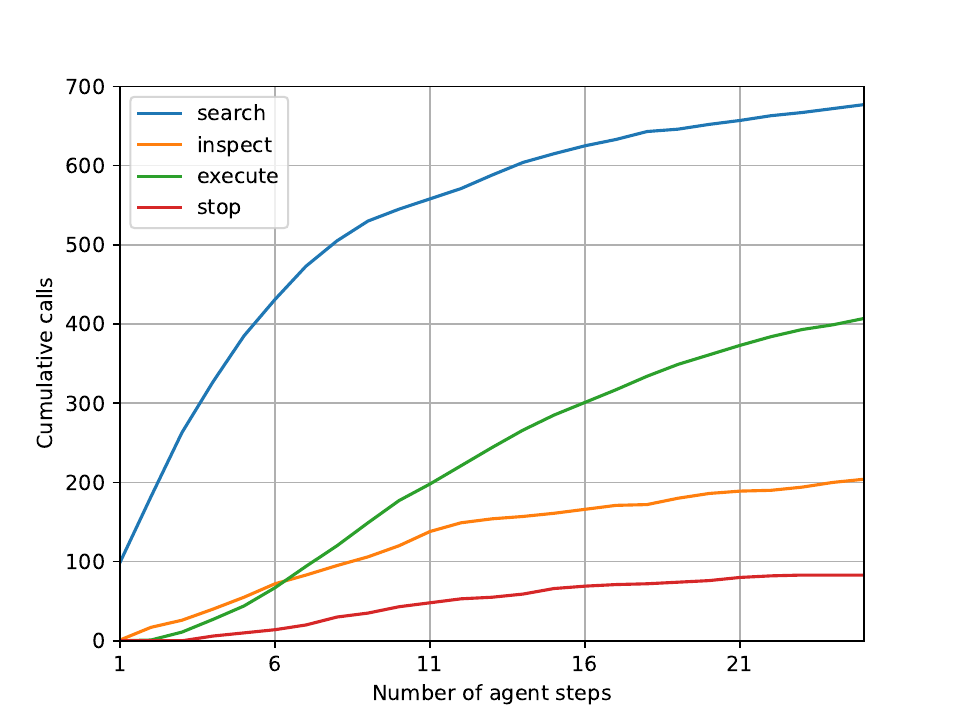}
    \includegraphics[width=0.45\linewidth]{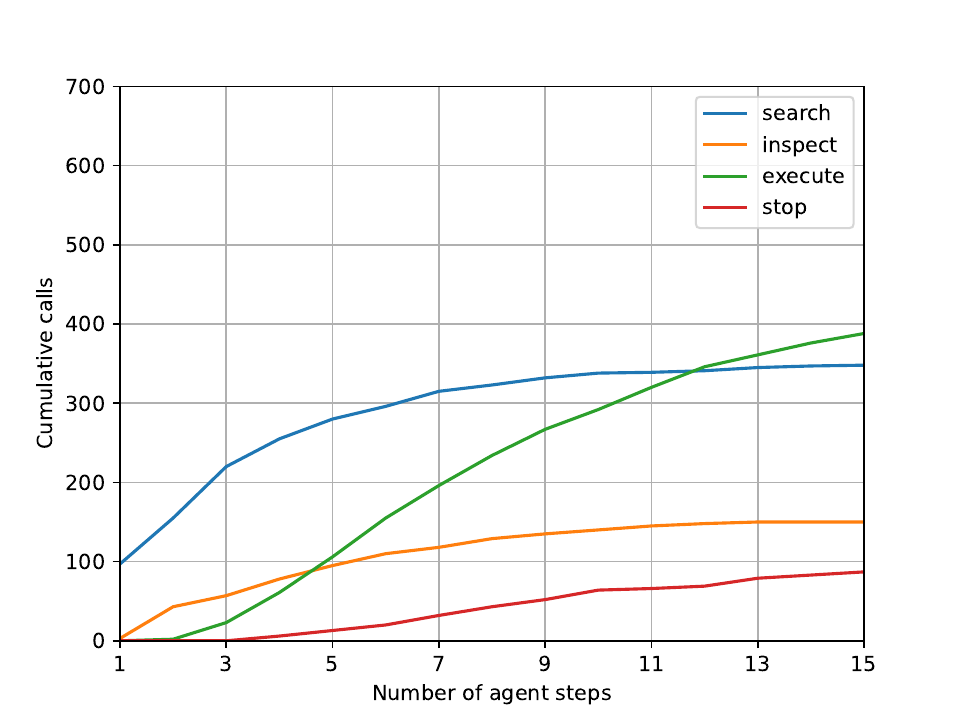}
    \caption{Cumulative count of each action up until a certain step. \lstinline{search_property}, \lstinline{search_class} and \lstinline{search_entity} tools are aggregated as \lstinline{search}, \lstinline{get_knowledgegraph_entry} and \lstinline{get_property_examples} are subsumed as \lstinline{inspect} and \lstinline{execute} refers to \lstinline{execute_sparql}. On the left side is the data for the Corporate KG, on the right is DBpedia.}
    \label{fig:placeholder}
\end{figure}

\begin{table}[]
    \centering
    \caption{Total number of actions during eval run for DBpedia and Corporate KG, in table form.}
    \label{tab:commands}
    \begin{tabular}{lrr}
        \toprule
        Action Name & Count DBpedia & Count Corporate\\
        \midrule
        \verb|search_entity| & 156 & 105\\
        \verb|get_knowledgegraph_entry| & 129 & 187 \\
        \verb|search_property| & 146 & 375\\
        \verb|search_class| & 46 & 197\\
        \verb|execute_sparql| & 388 & 407 \\
        \verb|stop| & 87 & 83\\
        \verb|get_property_examples| & 21 & 17 \\
        \bottomrule
    \end{tabular}
\end{table}

\begin{table}[]
    \centering
    \caption{Number of stop actions taken in each individual step. Steps not shown have a stop count of 0}
    \label{tab:num_stop_per_step}
    \begin{tabular}{lcccccccccccccccccccc|c}
        \toprule
         \textbf{Step} & 4&5&6&7&8&9&10&11&12&13&14&15&16&17&18&19&20&21&22&23&$\Sigma$  \\
         \midrule
         \textbf{DB} &  6 & 7 & 7 & 12 & 11 & 9 & 12 & 2 & 3 & 10 & 4 & 4 & - & - & - & - & - & - & - & - & 87 \\
         \textbf{CK} & 6&4&4&6&10&5&8&5&5&2&4&7&3&2&1&2&2&4&2&1& 83 \\
         \bottomrule
    \end{tabular}
\end{table}

\section{Conclusion and Future Work}

Current work warns about overestimating the results \cite{Gashkov2025SPARQLQueryGeneration}, thus more evaluation
in future work is probably needed related to this topic and maybe even more robust approaches.
This further analysis could as well profit from extended T2S-Metrics~\cite{Taghzouti2026T2SMetricsUnified}.

To circle back to the initial question of whether the lean version of the agent performs better than the original, we cannot arrive at a definitive answer.
While we could improve the performance of ARUQULA by incorporating lessons learned from the previous challenge, we did not manage to deploy a solid rewrite of the agent and incorporating better search tools \cite{10.1145/3701716.3715194} in time.
After fixing some of the issues and deploying the rewritten agent as endpoint C, we did see a tripling in performance compared to endpoint B on the Corporate KG (DBpedia failed due to technical issues on our side), but the results were still below ARUQULA.
Still, this shows us that a lean approach is viable and it will be our focus going forward.
We will now continue our work on making the rewritten agent functionally complete and getting its performance on par with ARUQULA, since we believe that a clean code base is the key to collaboration and innovation.

\begin{appendices}
\section{Online Resources}
The code is published
\begin{itemize}
    \item Endpoint A: \url{https://github.com/AKSW/ARUQULA/tree/aruqula}
    \item Endpoint B  and C: \url{https://gitlab.com/infai/cc-eti/text2sparql26-infai}
\end{itemize}

\end{appendices}

\begin{acknowledgments}
This work was partially supported by grants from the German Federal Ministry of Education and Research (BMBF) to the projects KupferDigital2 (13XP5230L), PROVIDER (13N17700) and ScaleTrust (16DTM312D).

\end{acknowledgments}

\section*{Declaration on Generative AI}

During the preparation of this work, the authors used LLMs and LanguageTool in order to: Grammar and spelling check, Paraphrase and reword. LLMs were also used to help coding. After using these services, the authors reviewed and edited the content as needed and take full responsibility for the publication’s content.


\bibliography{ref}

\begin{thebibliography}{31}
\expandafter\ifx\csname natexlab\endcsname\relax\def\natexlab#1{#1}\fi
\providecommand{\url}[1]{\texttt{#1}}
\providecommand{\href}[2]{#2}
\providecommand{\path}[1]{#1}
\providecommand{\DOIprefix}{doi:}
\providecommand{\ArXivprefix}{arXiv:}
\providecommand{\URLprefix}{URL: }
\providecommand{\Pubmedprefix}{pmid:}
\providecommand{\doi}[1]{\href{http://dx.doi.org/#1}{\path{#1}}}
\providecommand{\Pubmed}[1]{\href{pmid:#1}{\path{#1}}}
\providecommand{\bibinfo}[2]{#2}
\ifx\xfnm\relax \def\xfnm[#1]{\unskip,\space#1}\fi
\bibitem[{Brei et~al.(2025)Brei, B{\"u}hmann, Frey, Gerber, Meyer, Stadler, and Bulert}]{ref:Brei2025}
\bibinfo{author}{F.~Brei}, \bibinfo{author}{L.~B{\"u}hmann}, \bibinfo{author}{J.~Frey}, \bibinfo{author}{D.~Gerber}, \bibinfo{author}{L.-P. Meyer}, \bibinfo{author}{C.~Stadler}, \bibinfo{author}{K.~Bulert},
\newblock \bibinfo{title}{{ARUQULA} - an {LLM} based {Text2SPARQL} approach using {ReAct} and knowledge graph exploration utilities},
\newblock in: \bibinfo{booktitle}{First International TEXT2SPARQL Challenge, Co-Located with Text2KG at ESWC25}, \bibinfo{publisher}{CEUR Workshop Proceedings}, \bibinfo{address}{Portorož, Eslovênia}, \bibinfo{year}{2025}, pp. \bibinfo{pages}{49--53}. \URLprefix \url{https://ceur-ws.org/Vol-4094/paper4.pdf}.
\bibitem[{Marx et~al.(2025)Marx, do~Carmo, Gôlo, and Trump}]{text2sparql2025}
\bibinfo{editor}{E.~Marx}, \bibinfo{editor}{P.~do~Carmo}, \bibinfo{editor}{M.~Gôlo}, \bibinfo{editor}{S.~Trump} (Eds.), \bibinfo{title}{Preface of the First International TEXT2SPARQL Challenge (TEXT2SPARQL’25)}, \bibinfo{publisher}{CEUR Workshop Proceedings}, \bibinfo{address}{Portoroz, Slovenia}, \bibinfo{year}{2025}. \URLprefix \url{https://ceur-ws.org/Vol-4094/preface.pdf}.
\bibitem[{Höffner et~al.(2017)Höffner, Walter, Marx, Usbeck, Lehmann, and Ngonga~Ngomo}]{Hoeffner2017SurveychallengesQuestion}
\bibinfo{author}{K.~Höffner}, \bibinfo{author}{S.~Walter}, \bibinfo{author}{E.~Marx}, \bibinfo{author}{R.~Usbeck}, \bibinfo{author}{J.~Lehmann}, \bibinfo{author}{A.-C. Ngonga~Ngomo},
\newblock \bibinfo{title}{Survey on challenges of question answering in the semantic web},
\newblock \bibinfo{journal}{Semantic Web} \bibinfo{volume}{8} (\bibinfo{year}{2017}) \bibinfo{pages}{895--920}. \DOIprefix\doi{10.3233/sw-160247}.
\bibitem[{Fu et~al.(2020)Fu, Qiu, Tang, Li, Yu, and Sun}]{Fu2020SurveyComplexQuestion}
\bibinfo{author}{B.~Fu}, \bibinfo{author}{Y.~Qiu}, \bibinfo{author}{C.~Tang}, \bibinfo{author}{Y.~Li}, \bibinfo{author}{H.~Yu}, \bibinfo{author}{J.~Sun},
\newblock \bibinfo{title}{A survey on complex question answering over knowledge base: Recent advances and challenges}  (\bibinfo{year}{2020}). \DOIprefix\doi{10.48550/ARXIV.2007.13069}.
\bibitem[{Dubey et~al.(2019)Dubey, Banerjee, Abdelkawi, and Lehmann}]{Dubey2019LCQuAD2.0}
\bibinfo{author}{M.~Dubey}, \bibinfo{author}{D.~Banerjee}, \bibinfo{author}{A.~Abdelkawi}, \bibinfo{author}{J.~Lehmann}, \bibinfo{title}{LC-QuAD 2.0: A Large Dataset for Complex Question Answering over Wikidata and DBpedia}, \bibinfo{publisher}{Springer International Publishing}, \bibinfo{year}{2019}, pp. \bibinfo{pages}{69--78}. \DOIprefix\doi{10.1007/978-3-030-30796-7_5}.
\bibitem[{Usbeck et~al.(2023)Usbeck, Yan, Perevalov, Jiang, Schulz, Kraft, Möller, Huang, Reineke, Ngonga~Ngomo, Saleem, and Both}]{Usbeck2023QALD10}
\bibinfo{author}{R.~Usbeck}, \bibinfo{author}{X.~Yan}, \bibinfo{author}{A.~Perevalov}, \bibinfo{author}{L.~Jiang}, \bibinfo{author}{J.~Schulz}, \bibinfo{author}{A.~Kraft}, \bibinfo{author}{C.~Möller}, \bibinfo{author}{J.~Huang}, \bibinfo{author}{J.~Reineke}, \bibinfo{author}{A.-C. Ngonga~Ngomo}, \bibinfo{author}{M.~Saleem}, \bibinfo{author}{A.~Both},
\newblock \bibinfo{title}{{QALD}-10 – the 10th challenge on question answering over linked data: Shifting from {DBpedia} to wikidata as a {KG} for {KGQA}},
\newblock \bibinfo{journal}{Semantic Web}  (\bibinfo{year}{2023}) \bibinfo{pages}{1--15}. \DOIprefix\doi{10.3233/sw-233471}.
\bibitem[{Kovriguina et~al.(2023)Kovriguina, Teucher, Radyush, and Mouromtsev}]{Kovriguina2023SPARQLGENOP}
\bibinfo{author}{L.~Kovriguina}, \bibinfo{author}{R.~Teucher}, \bibinfo{author}{D.~Radyush}, \bibinfo{author}{D.~Mouromtsev},
\newblock \bibinfo{title}{{SPARQLGEN}: One-shot prompt-based approach for {SPARQL} query generation},
\newblock in: \bibinfo{booktitle}{International Conference on Semantic Systems}, volume \bibinfo{volume}{3526} of \textit{\bibinfo{series}{{CEUR} Workshop Proceedings}}, \bibinfo{publisher}{CEUR-WS.org}, \bibinfo{year}{2023}. \URLprefix \url{https://ceur-ws.org/Vol-3526/paper-08.pdf}.
\bibitem[{Auer et~al.(2023)Auer, Barone, Bartz, Cortes, Jaradeh, Karras, Koubarakis, Mouromtsev, Pliukhin, Radyush, Shilin, Stocker, and Tsalapati}]{Auer2023SciQAScientificQuestion}
\bibinfo{author}{S.~Auer}, \bibinfo{author}{D.~A.~C. Barone}, \bibinfo{author}{C.~Bartz}, \bibinfo{author}{E.~G. Cortes}, \bibinfo{author}{M.~Y. Jaradeh}, \bibinfo{author}{O.~Karras}, \bibinfo{author}{M.~Koubarakis}, \bibinfo{author}{D.~Mouromtsev}, \bibinfo{author}{D.~Pliukhin}, \bibinfo{author}{D.~Radyush}, \bibinfo{author}{I.~Shilin}, \bibinfo{author}{M.~Stocker}, \bibinfo{author}{E.~Tsalapati},
\newblock \bibinfo{title}{The sciqa scientific question answering benchmark for scholarly knowledge},
\newblock \bibinfo{journal}{Scientific Reports} \bibinfo{volume}{13} (\bibinfo{year}{2023}). \DOIprefix\doi{10.1038/s41598-023-33607-z}.
\bibitem[{Liu et~al.(2024)Liu, Semnani, Triedman, Xu, Zhao, and Lam}]{Liu2024Spinach}
\bibinfo{author}{S.~Liu}, \bibinfo{author}{S.~Semnani}, \bibinfo{author}{H.~Triedman}, \bibinfo{author}{J.~Xu}, \bibinfo{author}{I.~D. Zhao}, \bibinfo{author}{M.~Lam},
\newblock \bibinfo{title}{{SPINACH}: {SPARQL}-based information navigation for challenging real-world questions},
\newblock in: \bibinfo{editor}{Y.~Al-Onaizan}, \bibinfo{editor}{M.~Bansal}, \bibinfo{editor}{Y.-N. Chen} (Eds.), \bibinfo{booktitle}{Findings of the Association for Computational Linguistics: EMNLP 2024}, \bibinfo{publisher}{Association for Computational Linguistics}, \bibinfo{address}{Miami, Florida, USA}, \bibinfo{year}{2024}, pp. \bibinfo{pages}{15977--16001}. \DOIprefix\doi{10.18653/v1/2024.findings-emnlp.938}.
\bibitem[{Brei et~al.(2025)Brei, Meyer, and Martin}]{Brei2024Queryfy}
\bibinfo{author}{F.~Brei}, \bibinfo{author}{L.-P. Meyer}, \bibinfo{author}{M.~Martin},
\newblock \bibinfo{title}{Queryfy: from knowledge graphs to questions using open large language models: Enabling finetuning by question generation on given knowledge},
\newblock \bibinfo{journal}{it - Information Technology}  (\bibinfo{year}{2025}). \DOIprefix\doi{10.1515/itit-2024-0079}.
\bibitem[{Usbeck et~al.(2019)Usbeck, Röder, Hoffmann, Conrads, Huthmann, Ngonga-Ngomo, Demmler, and Unger}]{Usbeck2019Benchmarkingquestionanswering}
\bibinfo{author}{R.~Usbeck}, \bibinfo{author}{M.~Röder}, \bibinfo{author}{M.~Hoffmann}, \bibinfo{author}{F.~Conrads}, \bibinfo{author}{J.~Huthmann}, \bibinfo{author}{A.-C. Ngonga-Ngomo}, \bibinfo{author}{C.~Demmler}, \bibinfo{author}{C.~Unger},
\newblock \bibinfo{title}{Benchmarking question answering systems},
\newblock \bibinfo{journal}{Semantic Web} \bibinfo{volume}{10} (\bibinfo{year}{2019}) \bibinfo{pages}{293--304}. \DOIprefix\doi{10.3233/sw-180312}.
\bibitem[{Perevalov et~al.(2022)Perevalov, Yan, Kovriguina, Jiang, Both, and Usbeck}]{Perevalov2022KgqaLeaderboard}
\bibinfo{author}{A.~Perevalov}, \bibinfo{author}{X.~Yan}, \bibinfo{author}{L.~Kovriguina}, \bibinfo{author}{L.~Jiang}, \bibinfo{author}{A.~Both}, \bibinfo{author}{R.~Usbeck},
\newblock \bibinfo{title}{Knowledge graph question answering leaderboard: {A} community resource to prevent a replication crisis},
\newblock in: \bibinfo{editor}{N.~Calzolari}, \bibinfo{editor}{F.~B{\'{e}}chet}, \bibinfo{editor}{P.~Blache}, \bibinfo{editor}{K.~Choukri}, \bibinfo{editor}{C.~Cieri}, \bibinfo{editor}{T.~Declerck}, \bibinfo{editor}{S.~Goggi}, \bibinfo{editor}{H.~Isahara}, \bibinfo{editor}{B.~Maegaard}, \bibinfo{editor}{J.~Mariani}, \bibinfo{editor}{H.~Mazo}, \bibinfo{editor}{J.~Odijk}, \bibinfo{editor}{S.~Piperidis} (Eds.), \bibinfo{booktitle}{Proceedings of the Thirteenth Language Resources and Evaluation Conference, {LREC} 2022, Marseille, France, 20-25 June 2022}, \bibinfo{publisher}{European Language Resources Association}, \bibinfo{year}{2022}, pp. \bibinfo{pages}{2998--3007}. \URLprefix \url{https://aclanthology.org/2022.lrec-1.321}.
\bibitem[{Soru et~al.(2017)Soru, Marx, Moussallem, Publio, Valdestilhas, Esteves, and Neto}]{Soru2017SparqlForeignLanguage}
\bibinfo{author}{T.~Soru}, \bibinfo{author}{E.~Marx}, \bibinfo{author}{D.~Moussallem}, \bibinfo{author}{G.~Publio}, \bibinfo{author}{A.~Valdestilhas}, \bibinfo{author}{D.~Esteves}, \bibinfo{author}{C.~B. Neto},
\newblock \bibinfo{title}{Sparql as a foreign language.},
\newblock in: \bibinfo{editor}{J.~D. Fernández}, \bibinfo{editor}{S.~Hellmann} (Eds.), \bibinfo{booktitle}{Proceedings of the Posters and Demos Track of the 13th International Conference on Semantic Systems - SEMANTiCS2017}, volume \bibinfo{volume}{2044}, \bibinfo{year}{2017}. \URLprefix \url{https://ceur-ws.org/Vol-2044/paper14/paper14.pdf}.
\bibitem[{Meyer et~al.(2024{\natexlab{a}})Meyer, Stadler, Frey, Radtke, Junghanns, Meissner, Dziwis, Bulert, and Martin}]{Meyer2023ExperimentsWithChatGPT}
\bibinfo{author}{L.-P. Meyer}, \bibinfo{author}{C.~Stadler}, \bibinfo{author}{J.~Frey}, \bibinfo{author}{N.~Radtke}, \bibinfo{author}{K.~Junghanns}, \bibinfo{author}{R.~Meissner}, \bibinfo{author}{G.~Dziwis}, \bibinfo{author}{K.~Bulert}, \bibinfo{author}{M.~Martin},
\newblock \bibinfo{title}{Llm-assisted knowledge graph engineering: Experiments with chatgpt},
\newblock in: \bibinfo{editor}{C.~Zinke-Wehlmann}, \bibinfo{editor}{J.~Friedrich} (Eds.), \bibinfo{booktitle}{First Working Conference on Artificial Intelligence Development for a Resilient and Sustainable Tomorrow (AITomorrow) 2023}, Informatik aktuell, \bibinfo{year}{2024}{\natexlab{a}}, pp. \bibinfo{pages}{101--112}. \DOIprefix\doi{10.1007/978-3-658-43705-3_8}.
\bibitem[{Meyer et~al.(2024{\natexlab{b}})Meyer, Frey, Brei, and Arndt}]{Meyer2024AssessingSparqlCapabilititesLLM}
\bibinfo{author}{L.-P. Meyer}, \bibinfo{author}{J.~Frey}, \bibinfo{author}{F.~Brei}, \bibinfo{author}{N.~Arndt},
\newblock \bibinfo{title}{Assessing {SPARQL} capabilities of large language models},
\newblock in: \bibinfo{editor}{E.~Vakaj}, \bibinfo{editor}{S.~Iranmanesh}, \bibinfo{editor}{R.~Stamartina}, \bibinfo{editor}{N.~Mihindukulasooriya}, \bibinfo{editor}{S.~Tiwari}, \bibinfo{editor}{F.~Ortiz-Rodríguez}, \bibinfo{editor}{R.~Mcgranaghan} (Eds.), \bibinfo{booktitle}{Proceedings of the 3rd International Workshop on Natural Language Processing for Knowledge Graph Creation co-located with 20th International Conference on Semantic Systems ({SEMANTiCS} 2024)}, volume \bibinfo{volume}{3874} of \textit{\bibinfo{series}{{CEUR} Workshop Proceedings}}, \bibinfo{year}{2024}{\natexlab{b}}, pp. \bibinfo{pages}{35--53}. \URLprefix \url{https://ceur-ws.org/Vol-3874/paper3.pdf}.
\bibitem[{Brei et~al.(2024)Brei, Frey, and Meyer}]{Brei2024LeveragingSmallLanguage}
\bibinfo{author}{F.~Brei}, \bibinfo{author}{J.~Frey}, \bibinfo{author}{L.-P. Meyer},
\newblock \bibinfo{title}{Leveraging small language models for text2sparqltasks to improve the resilience of ai assistance},
\newblock in: \bibinfo{editor}{J.~Holze}, \bibinfo{editor}{S.~Tramp}, \bibinfo{editor}{M.~Martin}, \bibinfo{editor}{S.~Auer}, \bibinfo{editor}{R.~Usbeck}, \bibinfo{editor}{N.~Krdzavac} (Eds.), \bibinfo{booktitle}{Proceedings of the Third International Workshop on Linked Data-driven Resilience Research 2024 (D2R2'24), colocated with ESWC 2024}, volume \bibinfo{volume}{3707} of \textit{\bibinfo{series}{{CEUR} Workshop Proceedings}}, \bibinfo{publisher}{CEUR-WS.org}, \bibinfo{year}{2024}. \URLprefix \url{https://ceur-ws.org/Vol-3707/D2R224_paper_5.pdf}.
\bibitem[{Meyer et~al.(2023)Meyer, Frey, Junghanns, Brei, Bulert, Gründer-Fahrer, and Martin}]{Meyer2023DevelopingScalableBenchmark}
\bibinfo{author}{L.-P. Meyer}, \bibinfo{author}{J.~Frey}, \bibinfo{author}{K.~Junghanns}, \bibinfo{author}{F.~Brei}, \bibinfo{author}{K.~Bulert}, \bibinfo{author}{S.~Gründer-Fahrer}, \bibinfo{author}{M.~Martin},
\newblock \bibinfo{title}{Developing a scalable benchmark for assessing large language models in knowledge graph engineering},
\newblock in: \bibinfo{editor}{N.~Keshan}, \bibinfo{editor}{S.~Neumaier}, \bibinfo{editor}{A.~L. Gentile}, \bibinfo{editor}{S.~Vahdati} (Eds.), \bibinfo{booktitle}{Proceedings of the Posters and Demo Track of the 19th International Conference on Semantic Systems (SEMANTICS 2023)}, volume \bibinfo{volume}{3526} of \textit{\bibinfo{series}{{CEUR} Workshop Proceedings}}, \bibinfo{publisher}{CEUR-WS.org}, \bibinfo{year}{2023}. \URLprefix \url{https://ceur-ws.org/Vol-3526/paper-04.pdf}.
\bibitem[{Meyer et~al.(2025)Meyer, Frey, Heim, Brei, Stadler, Junghanns, and Martin}]{Meyer2025LLMKGBench3}
\bibinfo{author}{L.-P. Meyer}, \bibinfo{author}{J.~Frey}, \bibinfo{author}{D.~Heim}, \bibinfo{author}{F.~Brei}, \bibinfo{author}{C.~Stadler}, \bibinfo{author}{K.~Junghanns}, \bibinfo{author}{M.~Martin}, \bibinfo{title}{LLM-KG-Bench 3.0: A Compass for SemanticTechnology Capabilities in the Ocean of LLMs}, \bibinfo{publisher}{Springer Nature Switzerland}, \bibinfo{year}{2025}, pp. \bibinfo{pages}{280--296}. \DOIprefix\doi{10.1007/978-3-031-94578-6_16}.
\bibitem[{Frey et~al.(2025)Frey, Meyer, Brei, Gruender, and Martin}]{Frey2024AssessingEvolutionLLM}
\bibinfo{author}{J.~Frey}, \bibinfo{author}{L.-P. Meyer}, \bibinfo{author}{F.~Brei}, \bibinfo{author}{S.~Gruender}, \bibinfo{author}{M.~Martin},
\newblock \bibinfo{title}{Assessing the evolution of {LLM} capabilities for knowledge graph engineering in 2023},
\newblock in: \bibinfo{booktitle}{The Semantic Web: {ESWC} 2024 Satellite Events}, \bibinfo{publisher}{Springer Nature Switzerland}, \bibinfo{year}{2025}, pp. \bibinfo{pages}{51--60}. \DOIprefix\doi{10.1007/978-3-031-78952-6_5}.
\bibitem[{Heim et~al.(2025)Heim, Meyer, Schröder, Frey, and Dengel}]{Heim2025ScalingLawsKgeTasks}
\bibinfo{author}{D.~Heim}, \bibinfo{author}{L.-P. Meyer}, \bibinfo{author}{M.~Schröder}, \bibinfo{author}{J.~Frey}, \bibinfo{author}{A.~Dengel},
\newblock \bibinfo{title}{How do scaling laws apply to knowledge graph engineering tasks? the impact of model size on large language model performance},
\newblock in: \bibinfo{booktitle}{ESWC 2025 Workshops and Tutorials Joint Proceedings}, volume \bibinfo{volume}{3977} of \textit{\bibinfo{series}{{CEUR} Workshop Proceedings}}, \bibinfo{year}{2025}. \URLprefix \url{https://ceur-ws.org/Vol-3977/elmke-3.pdf}.
\bibitem[{Meyer et~al.(2026)Meyer, Frey, Brei, Heim, Gründer-Fahrer, Todorovikj2, Stadler, Schröder, Arndt, and Martin}]{Meyer2025EvaluatingLLMsForRdf}
\bibinfo{author}{L.-P. Meyer}, \bibinfo{author}{J.~Frey}, \bibinfo{author}{F.~Brei}, \bibinfo{author}{D.~Heim}, \bibinfo{author}{S.~Gründer-Fahrer}, \bibinfo{author}{S.~Todorovikj2}, \bibinfo{author}{C.~S. Stadler}, \bibinfo{author}{M.~Schröder}, \bibinfo{author}{N.~Arndt}, \bibinfo{author}{M.~Martin},
\newblock \bibinfo{title}{Evaluating large language models for {RDF} knowledge graph related tasks - the {LLM-KG-Bench-Framework} 3},
\newblock \bibinfo{journal}{Semantic Web – Interoperability, Usability, Applicability} \bibinfo{volume}{17} (\bibinfo{year}{2026}). \DOIprefix\doi{10.1177/22104968261461351}.
\bibitem[{Berezin et~al.(2025)Berezin, Avdeev, and Somov}]{ref:Berezin2025}
\bibinfo{author}{D.~Berezin}, \bibinfo{author}{R.~Avdeev}, \bibinfo{author}{O.~Somov},
\newblock \bibinfo{title}{{AIRI} team in {Text2SPARQL} challenge: {Text-To-SPARQL} executor for question-answering over knowledge graphs},
\newblock in: \bibinfo{booktitle}{First International TEXT2SPARQL Challenge, Co-Located with Text2KG at ESWC25}, \bibinfo{publisher}{CEUR Workshop Proceedings}, \bibinfo{address}{Portorož, Eslovênia}, \bibinfo{year}{2025}, pp. \bibinfo{pages}{54--66}. \URLprefix \url{https://ceur-ws.org/Vol-4094/paper5.pdf}.
\bibitem[{Dorsch et~al.(2025)Dorsch, Henselmann, and Harth}]{ref:Dorsch2025}
\bibinfo{author}{R.~Dorsch}, \bibinfo{author}{D.~Henselmann}, \bibinfo{author}{A.~Harth},
\newblock \bibinfo{title}{Graf von data: A knowledge graph question answering agent for organisational usage},
\newblock in: \bibinfo{booktitle}{First International TEXT2SPARQL Challenge, Co-Located with Text2KG at ESWC25}, \bibinfo{publisher}{CEUR Workshop Proceedings}, \bibinfo{address}{Portorož, Eslovênia}, \bibinfo{year}{2025}, pp. \bibinfo{pages}{32--48}. \URLprefix \url{https://ceur-ws.org/Vol-4094/paper3.pdf}.
\bibitem[{Perevalov and Andreas(2025)}]{ref:Perevalov2025}
\bibinfo{author}{A.~Perevalov}, \bibinfo{author}{B.~Andreas},
\newblock \bibinfo{title}{{Text-to-SPARQL} goes beyond english: Multilingual question answering over knowledge graphs through human-inspired reasoning},
\newblock in: \bibinfo{booktitle}{First International TEXT2SPARQL Challenge, Co-Located with Text2KG at ESWC25}, \bibinfo{publisher}{CEUR Workshop Proceedings}, \bibinfo{address}{Portorož, Eslovênia}, \bibinfo{year}{2025}, pp. \bibinfo{pages}{67--73}. \URLprefix \url{https://ceur-ws.org/Vol-4094/paper6.pdf}.
\bibitem[{Soru et~al.(2025)Soru, Joshi, Tiwari, Shahinmoghadam, and Panchbhai}]{ref:Soru2025}
\bibinfo{author}{T.~Soru}, \bibinfo{author}{S.~Joshi}, \bibinfo{author}{S.~Tiwari}, \bibinfo{author}{M.~Shahinmoghadam}, \bibinfo{author}{A.~Panchbhai},
\newblock \bibinfo{title}{Question answering over {DBpedia} with fine-tuned autoregressive models},
\newblock in: \bibinfo{booktitle}{First International TEXT2SPARQL Challenge, Co-Located with Text2KG at ESWC25}, \bibinfo{publisher}{CEUR Workshop Proceedings}, \bibinfo{address}{Portorož, Eslovênia}, \bibinfo{year}{2025}, pp. \bibinfo{pages}{20--31}. \URLprefix \url{https://ceur-ws.org/Vol-4094/paper2.pdf}.
\bibitem[{Wardenga and K{\"a}fer(2025)}]{ref:Wardenga2025}
\bibinfo{author}{J.~G. Wardenga}, \bibinfo{author}{T.~K{\"a}fer},
\newblock \bibinfo{title}{Leveraging data shapes in large language model contexts for question answering on public and private knowledge graphs},
\newblock in: \bibinfo{booktitle}{First International TEXT2SPARQL Challenge, Co-Located with Text2KG at ESWC25}, \bibinfo{publisher}{CEUR Workshop Proceedings}, \bibinfo{address}{Portorož, Eslovênia}, \bibinfo{year}{2025}, pp. \bibinfo{pages}{1--19}. \URLprefix \url{https://ceur-ws.org/Vol-4094/paper1.pdf}.
\bibitem[{Yao et~al.(2023)Yao, Zhao, Yu, Du, Shafran, Narasimhan, and Cao}]{yao2023react}
\bibinfo{author}{S.~Yao}, \bibinfo{author}{J.~Zhao}, \bibinfo{author}{D.~Yu}, \bibinfo{author}{N.~Du}, \bibinfo{author}{I.~Shafran}, \bibinfo{author}{K.~Narasimhan}, \bibinfo{author}{Y.~Cao},
\newblock \bibinfo{title}{React: Synergizing reasoning and acting in language models},
\newblock in: \bibinfo{booktitle}{International Conference on Learning Representations (ICLR)}, \bibinfo{year}{2023}.
\bibitem[{Sun et~al.(2023)Sun, Xu, Tang, Wang, Lin, Gong, Ni, Shum, and Guo}]{Sun2023ThinkGraphDeep}
\bibinfo{author}{J.~Sun}, \bibinfo{author}{C.~Xu}, \bibinfo{author}{L.~Tang}, \bibinfo{author}{S.~Wang}, \bibinfo{author}{C.~Lin}, \bibinfo{author}{Y.~Gong}, \bibinfo{author}{L.~M. Ni}, \bibinfo{author}{H.-Y. Shum}, \bibinfo{author}{J.~Guo},
\newblock \bibinfo{title}{Think-on-graph: Deep and responsible reasoning of large language model on knowledge graph}  (\bibinfo{year}{2023}). \DOIprefix\doi{10.48550/ARXIV.2307.07697}. \href{http://arxiv.org/abs/2307.07697}{{\tt arXiv:2307.07697}}.
\bibitem[{Gashkov et~al.(2025)Gashkov, Perevalov, Eltsova, and Both}]{Gashkov2025SPARQLQueryGeneration}
\bibinfo{author}{A.~Gashkov}, \bibinfo{author}{A.~Perevalov}, \bibinfo{author}{M.~Eltsova}, \bibinfo{author}{A.~Both}, \bibinfo{title}{{SPARQL} Query Generation with {LLMs}: Measuring the Impact of Training Data Memorization and Knowledge Injection}, \bibinfo{publisher}{Springer Nature Switzerland}, \bibinfo{year}{2025}, pp. \bibinfo{pages}{177--192}. \DOIprefix\doi{10.1007/978-3-031-97207-2_14}.
\bibitem[{Taghzouti et~al.(2026)Taghzouti, Jiang, Juign{\'e}, Navet, Gandon, Michel, and Nothias}]{Taghzouti2026T2SMetricsUnified}
\bibinfo{author}{Y.~Taghzouti}, \bibinfo{author}{T.~Jiang}, \bibinfo{author}{C.~Juign{\'e}}, \bibinfo{author}{B.~Navet}, \bibinfo{author}{F.~Gandon}, \bibinfo{author}{F.~Michel}, \bibinfo{author}{L.-F. Nothias},
\newblock \bibinfo{title}{{T2S-Metrics: Unified Library for Evaluating SPARQL Queries Generated From Natural Language}},
\newblock in: \bibinfo{editor}{CEUR} (Ed.), \bibinfo{booktitle}{{Proceedings of the Third International Workshop on Evaluation of Language Models in Knowledge Engineering (ELMKE 2026) co-located with the 23rd European Semantic Web Conference (ESWC 2026)}}, \bibinfo{address}{Dubrovnik, Croatia}, \bibinfo{year}{2026}. \URLprefix \url{https://inria.hal.science/hal-05598018}.
\bibitem[{Frey et~al.(2025)Frey, Ferraz, and Hofer}]{10.1145/3701716.3715194}
\bibinfo{author}{J.~Frey}, \bibinfo{author}{L.~Ferraz}, \bibinfo{author}{M.~Hofer},
\newblock \bibinfo{title}{Pots - a polyparadigmatic ontology term search with fine-grained context steering using hyper-level vector spaces},
\newblock in: \bibinfo{booktitle}{Companion Proceedings of the ACM on Web Conference 2025}, WWW '25, \bibinfo{publisher}{Association for Computing Machinery}, \bibinfo{address}{New York, NY, USA}, \bibinfo{year}{2025}, p. \bibinfo{pages}{2831–2834}. \URLprefix \url{https://doi.org/10.1145/3701716.3715194}. \DOIprefix\doi{10.1145/3701716.3715194}.

\end{thebibliography}

\clearpage
\pagestyle{plain}
\cfoot*{} 

\section*{Metadata for this article}

\begin{description}
    \item[Title:] Refining ARUQULA vs. Rebuilding It from Scratch at Text2SPARQL 2026:\\ When Less Is Not (Yet) More
    \item[Authors:] Felix Brei and Lars-Peter Meyer and Johannes Frey
    \item[challenge:] \href{https://https://text2sparql.aksw.org/2026}{2nd International Text2SPARQL Challenge 2026}, Co-Located with \href{https://aiisc.ai/text2kg2026/}{Text2KG} @ \href{https://2026.eswc-conferences.org/}{ESWC 2026}
    \item[challenge evaluation:] April~2026
    \item[peer review status:] accepted by peer review (7.~9.~2026)
    \item[proceedings:] \href{https://doi.org/10.15488/22504}{doi:10.15488/22504}, published October~2026
    \item[Bibtex entry:] 
\end{description}

\begin{scriptsize}
  \begin{verbatim}
@InProceedings{Brei12026RefiningAruqulaVsRebuilding,
  author    = {Felix Brei and Lars-Peter Meyer and Johannes Frey},
  title     = {Refining ARUQULA vs. Rebuilding It from Scratch atText2SPARQL 2026: When Less Is Not (Yet) More},
  booktitle = {Text2SPARQL'26: Proceedings of the 2nd International Text2SPARQL Challenge},
  publisher = {Hannover : Institutionelles Repositorium der Leibniz Universität Hannover},
  editor    = {Paulo do Carmo and Edgard Marx and Marcos Gôlo and Sebastian Tramp},
  year      = {2026},
  pages     = {8-15},
  url       = {https://doi.org/10.15488/22504},
}
   
  \end{verbatim}
\end{scriptsize}

\end{document}